\documentclass{article}
\newif\ifmidtraining
\midtrainingtrue
\PassOptionsToPackage{numbers,sort&compress}{natbib}
\usepackage[nonanonymous]{neurips_2026}
\makeatletter                                                                                                                                                                                  
\renewcommand{\@notice}{}                                                                                                                                                                      
\makeatother  
\usepackage[T1]{fontenc}
\usepackage[utf8]{inputenc}
\usepackage{microtype}
\usepackage{url}
\usepackage{amsmath,amssymb,bm}
\usepackage{booktabs,array}
\usepackage{graphicx}
\usepackage{xcolor}
\usepackage{placeins}
\usepackage{hyperref}
\hypersetup{hidelinks,pdfauthor={}}
\DeclareUnicodeCharacter{00B0}{\ensuremath{^{\circ}}}

\newcommand{\FK}{\mathrm{FK}}

\newcommand{\R}{\mathbb{R}}

\title{KA-VLA: A Kinematics-Aware Vision-Language-Action Model for Cross-Embodiment Transfer}
\author{%
  Bing Huang\thanks{These authors contributed equally and share first authorship.}\quad
  Xin Deng\footnotemark[1]\quad
  Liulong Ma\footnotemark[1]\hspace{0.5em}\thanks{Corresponding author: \texttt{ma.liulong@byd.com}.}\quad
  Yunfan Fu\\
  \textbf{Bo Li\quad Yu Zhu\quad Yusheng Mu}\\[0.5em]
  {\small Automotive New Technology Research Institute, BYD Company Limited}\\[0.5em]
  {\small\texttt{\{huang.bing12, deng.xin, ma.liulong, fu.yunfan,}}\\
  {\small\texttt{li.bo146, zhu.yu8, mu.yusheng\}@byd.com}}%
}
\begin{document}                                                                                                                                                                                                 
\nolinenumbers 
\maketitle

\begin{abstract}
Learning from diverse robot embodiments requires VLA models to capture both shared manipulation skills and embodiment-specific kinematics, making effective representations of robot structure important for policy learning and cross-embodiment generalization. We propose KA-VLA, a kinematics-aware vision-language-action model that explicitly conditions action generation on robot morphology. At its core is a structure encoder that uses the Product-of-Exponentials (POE) formulation to encode diverse robot kinematics in a shared latent space. Pretrained on synthetic embodiments with forward and inverse kinematics objectives, the encoder learns structural representations that are combined with joint states to form joint-level kinematic tokens. These tokens provide explicit structural and state information alongside visual and language inputs, enabling the policy to incorporate the target robot's kinematics without target-policy fine-tuning. \ifmidtraining
The learned representation generalizes to unseen robot morphologies. On X-RoboTwin, KA-VLA raises held-out-target success from 54.3\% to 64.3\%, exceeding a baseline trained with target-robot demonstrations (60.0\%). Multi-embodiment mid-training further increases success to 68.6\%, demonstrating the benefit of broader robot experience.
\fi
\end{abstract}

\begin{figure}[t]
\centering
\includegraphics[width=\textwidth]{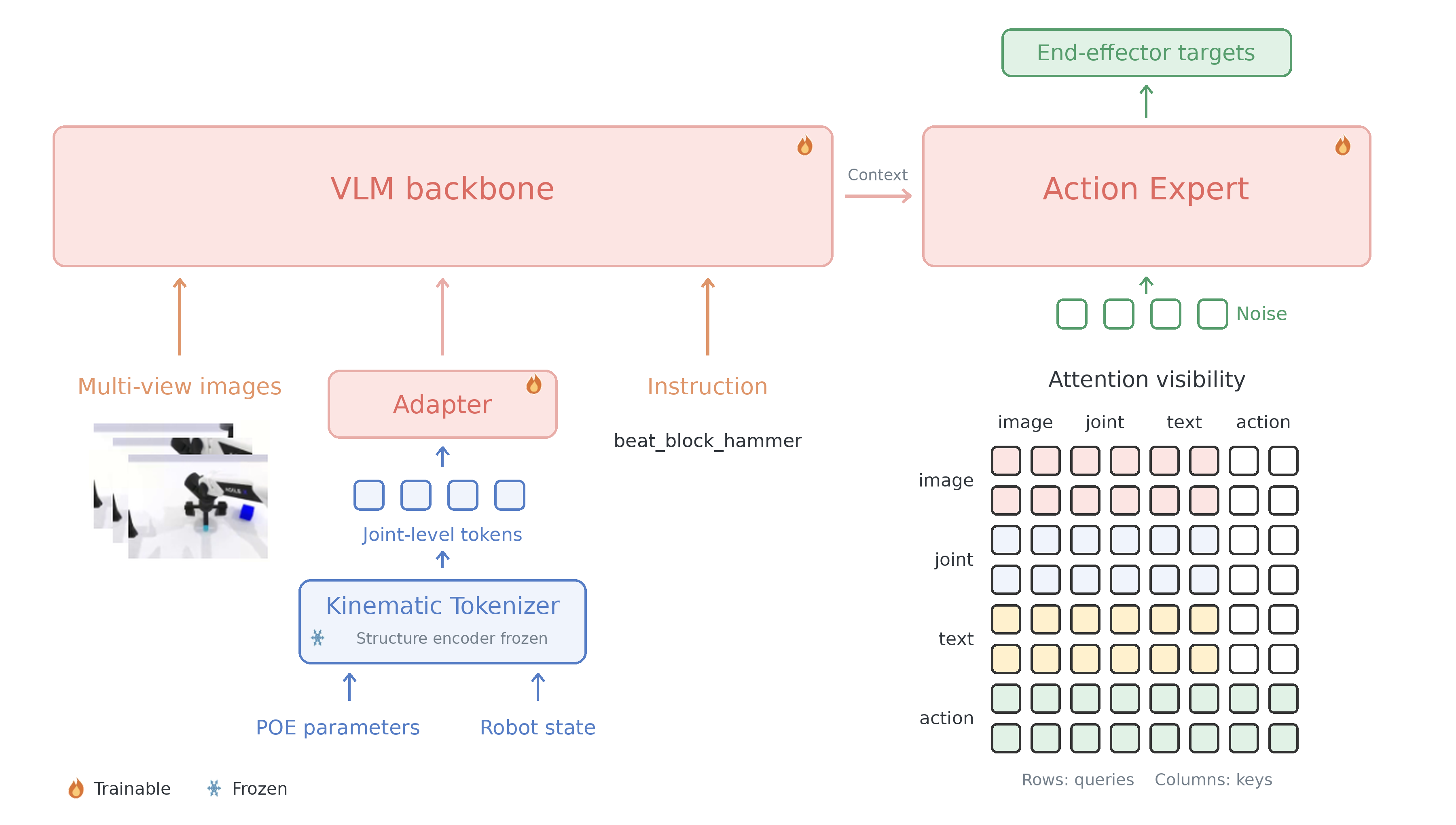}
\caption{KA-VLA (flame/snowflake: trainable/frozen; the Tokenizer's snowflake denotes its StructureEncoder). Adapted kinematic tokens join images and language in the prefix. The flow-matching expert attends to this prefix and predicts EEF targets and gripper openings. The attention mask follows the image--joint--text prefix order: prefix attention is bidirectional; actions see all prefix tokens, but not the reverse. Action tokens attend bidirectionally within their block.}
\label{fig:arch}
\end{figure}

\section{Introduction}
\label{sec:intro}

Vision-language-action (VLA) models extend learning from physical interaction~\cite{levine2016end,driess2023palme} by combining visual observations, language instructions, and action prediction~\cite{brohan2023rt2,openxembodiment2024,kim2024openvla}. Learning across robot embodiments offers a way to share manipulation experience rather than collecting an independent dataset for every platform. Yet shared task semantics do not imply shared kinematics: the mapping from joint state to end-effector motion depends on joint axes, link geometry, and the number of degrees of freedom. A policy transferring a task must therefore accommodate how the target robot's structure changes the motions available to it.

Multi-embodiment co-training pools experience across robots~\cite{openxembodiment2024,kim2024openvla,ghosh2024octo,doshi2024crossformer,ji2025oxeauge,abotm0}, while action representations and common interfaces facilitate learning across heterogeneous action spaces~\cite{pertsch2025fast,agibot2025colosseo,zha2026lap,zheng2025uniact,bauer2025latent,chen2024mirage,mu2026opfa,zhi2026motif}. Morphology-conditioned policies additionally make robot structure available to the model~\cite{wang2018nervenet,chen2018hardware,huang2020one,gupta2022metamorph,patel2024getzero,wang2024hpt,suzuki2026morphology}. These directions motivate a complementary question: can a representation learned explicitly from the relationship between robot structure, joint state, and end-effector motion improve VLA transfer? Rather than relying solely on task demonstrations to learn this relationship, we use synthetic kinematic supervision before policy learning.

We introduce \textbf{Kinematics-Aware VLA (KA-VLA)}, which learns joint-level kinematic primitives and uses them to condition action generation. The Product of Exponentials (POE) formulation~\cite{murray1994mathematical} describes a serial chain through joint screws and a home end-effector pose, without assigning per-link frames. It provides both a common geometric input across different joint counts and an analytical source of pose and Jacobian supervision. We pretrain a structure encoder and joint-state projection on synthetic forward and inverse kinematics tasks, then freeze the structure encoder for VLA conditioning. This separates learning the kinematic representation from learning how to use it for manipulation. We evaluate the two questions in turn: whether the representation generalizes from synthetic arms to X-RoboTwin embodiments, and whether incorporating it improves policy transfer to an embodiment held out from post-training. We make three contributions:
\begin{itemize}
\item \textbf{Kinematics-supervised embodiment representation learning}: We learn a shared representation of robot structure through kinematic supervision on diverse synthetic embodiments. This approach captures the relationship between robot geometry, joint states, and end-effector motion without requiring task demonstrations for representation pretraining.
\ifmidtraining
\item \textbf{Morphology-conditioned learning from multi-embodiment data}: By combining canonicalized joint-level representations with a shared EEF action interface, KA-VLA separates embodiment-specific geometry from motion patterns shared across tasks, enabling more effective use of cross-embodiment demonstrations. Multi-embodiment policy mid-training further improves held-out-target success from 64.3\% to 68.6\%, supporting the value of this shared learning interface.
\fi
\item \textbf{Improved zero-shot cross-embodiment transfer}: With four source embodiments, KA-VLA achieves 64.3\% success on the held-out target, compared with 54.3\% for the baseline. It also outperforms a five-embodiment baseline trained with target demonstrations (60.0\%). Here, zero-shot denotes transfer without target-policy post-training or fine-tuning.
\end{itemize}

\section{Related Work}
\label{sec:related}

\subsection{Morphology Representation and Pretraining}
Hardware Conditioned Policies concatenate geometric descriptors with robot states~\cite{chen2018hardware}, while shared modular policies exploit robot connectivity through message passing~\cite{huang2020one}. MetaMorph combines morphology and proprioception in module-level tokens~\cite{gupta2022metamorph}. GET-Zero adds forward-kinematics auxiliary supervision to graph-aware policy distillation~\cite{patel2024getzero}. For independent representation pretraining, OPFA reconstructs joint angles from kinematically generated point clouds~\cite{mu2026opfa}, and RoboMorpher learns a joint-level tokenizer on synthetic morphology--state pairs through joint-angle and FK reconstruction~\cite{lin2026robomorpher}. EmbodiX pretrains hierarchical structural features through graph reconstruction and structural prediction~\cite{wang2026embodix}. MorphIK uses canonicalized kinematic descriptions for morphology-conditioned inverse kinematics~\cite{clasmeier2026morphik}.

KA-VLA combines canonicalized geometry with independent synthetic kinematic pretraining. Its structure encoder separates morphology from mounting pose, absolute scale, and instantaneous joint state, while pose, Jacobian, and differential-IK objectives supervise the relationship between structure, state, and motion. We evaluate representation generalization on robot morphologies excluded from synthetic pretraining without weight updates, separately from downstream policy transfer.

\subsection{Morphology Conditioning in VLA Models}
Suzuki et al.~\cite{suzuki2026morphology} impose topology-aware attention and joint-attribute modulation within the action expert; KA-VLA instead supplies pretrained kinematic features through the multimodal input prefix. OmniAct encodes scene-grounded, state-dependent kinematic nodes~\cite{fan2026omniact}; our structure encoder operates on canonicalized geometry, separating morphology from mounting pose and joint state before these are reintroduced for policy conditioning. EmbodiX also freezes a pretrained structural encoder, but uses task-dependent routing over hierarchical structural tokens~\cite{wang2026embodix}; KA-VLA directly adapts joint-level features learned through kinematic supervision into prefix tokens. RoboMorpher uses a pretrained tokenizer for state encoding and joint-action decoding~\cite{lin2026robomorpher}; we retain an end-effector (EEF) target action space and discard the kinematic pretraining heads. Moreover, RoboMorpher's downstream policies use demonstrations from the evaluated embodiments, whereas our four-robot setting excludes target demonstrations from policy post-training.

Together, our design combines canonicalized morphology pretraining with input-side VLA conditioning, evaluating representation generalization and zero-shot policy transfer separately. Four-robot KA-VLA achieves 64.3\% success on the held-out target, exceeding the 60.0\% of our five-robot baseline trained with target demonstrations (Table~\ref{tab:main}).

\section{Method}
\label{sec:method}

\subsection{Problem Formulation}
\label{sec:problem}

\textbf{Embodiment.} A serial embodiment $\mathcal{E}$ is described by POE parameters $\{\mathcal{S},M\}$: the screws of $N$ joints and the home end-effector pose. POE supports revolute and prismatic joints without per-link frames and defines analytical forward kinematics $\FK(\mathcal{S},M,q)=\prod_{i=1}^{N}e^{[S_i]q_i}M$, where $[S_i]$ is the matrix representation of the joint screw~\cite{murray1994mathematical}. Left/right arms have independent POE parameters, base poses $T_{\mathrm{base}}$, and reaches $L$; below we describe one arm.

\textbf{Cross-embodiment transfer.} Given source embodiments $\mathcal{E}_s=\{\mathcal{E}_1,\dots,\mathcal{E}_{n_s}\}$ and demonstrations $\mathcal{D}_s=\{\mathcal{D}_1,\dots,\mathcal{D}_{n_s}\}$, where $\mathcal{D}_i=\{(o_t^i,l^i,q_t^i,a_t^i)\}_{t=1}^{H_i}$ contains images, language, joint states, and actions, we post-train $\pi_\theta$ on $\mathcal{D}_s$ and deploy on $\mathcal{E}_t\notin\mathcal{E}_s$ using its geometry, without target-policy fine-tuning. The verified holdout concerns policy post-training: target exposure in the shared $\pi_{0.5}$ initialization remains unverified, so strict zero-shot transfer across all training stages is not established.

\begin{figure}[!htbp]
\centering
\includegraphics[width=\textwidth]{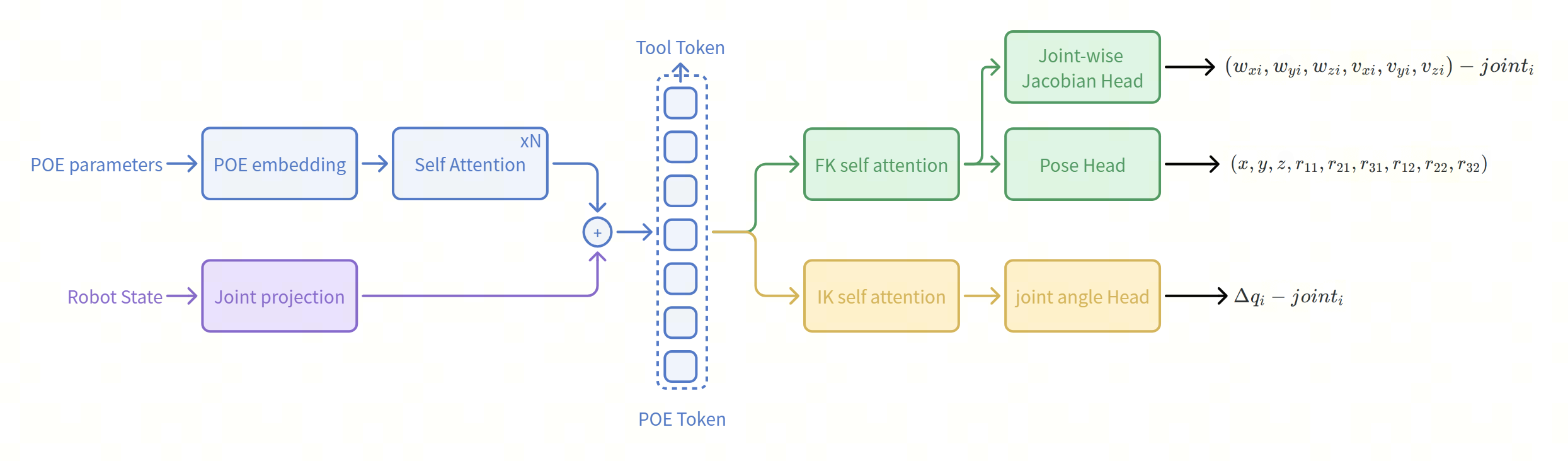}
\caption{Stage-1 pretraining. Shared structure and joint-state encoding feeds FK and differential-IK branches. The FK branch predicts pose and Jacobian columns. The IK branch additionally receives the relative target pose; analytical FK evaluates the predicted joint update. Only the StructureEncoder and shared Joint projection transfer to Stage 2.}
\label{fig:stage1}
\end{figure}

\subsection{Overall Architecture}
\label{sec:arch}

KA-VLA follows the $\pi_{0.5}$ VLM/action-expert architecture~\cite{black2025pi05} (Figure~\ref{fig:arch}). The VLM processes a prefix of visual, language, and adapted kinematic tokens; a flow-matching action expert~\cite{lipman2023flow}, with separate Transformer weights as in $\pi_0$~\cite{black2024pi0}, attends to this prefix to generate continuous actions. \textbf{Stage 1} uses a shared encoder and FK/IK branches (Figure~\ref{fig:stage1}) to learn the kinematic representation through synthetic pose, Jacobian, and differential-IK supervision. \textbf{Stage 2} freezes the StructureEncoder and learns to use the state-conditioned joint tokens through the Adapter and policy on source demonstrations. FK/IK decoder branches are not transferred into the policy.

\subsection{Stage 1: Kinematic Representation Learning}\label{sec:stage1}\label{sec:training}

Stage 1 learns geometry- and state-conditioned features from synthetic arms, using analytical POE poses and Jacobians as supervision without collecting task demonstrations. The synthetic arm-pool construction, canonicalization, and sampling procedure are provided in Appendix~\ref{sec:exp-stage1}.

\subsubsection{Structure encoder and joint-state tokens}\label{sec:tokenizer}

To represent different embodiments through a common interface, we separate the encoding of robot structure from that of its instantaneous joint state. The structure encoder describes the arm's geometry, while the joint-state projection conditions this representation on its current configuration.

\textbf{Input canonicalization.} Before encoding, robot descriptions are canonicalized to reduce variation in base-frame placement, joint-coordinate conventions, and absolute scale. Inspired by MorphIK~\cite{clasmeier2026morphik}, we express geometry in an arm-relative frame, standardize joint zero positions and axis signs, and normalize geometric lengths by arm reach. This preprocessing makes structural inputs comparable across embodiments rather than dependent on their original coordinate conventions. The canonicalization procedure is detailed in Appendix~\ref{sec:exp-stage1}.

\textbf{Joint and tool features.} For joint $i\in\{1,\dots,N\}$, the structure input concatenates POE geometry and joint attributes:
\begin{equation}
f_i^p=\left[\omega_i;\frac{p_i}{L};\frac{v_i}{L};b_{\mathrm{prismatic}};b_{\mathrm{limit}};q_i^{\mathrm{lo}};q_i^{\mathrm{hi}};r_i;1-r_i\right]\in\R^{15},
\qquad r_i=\frac{i-1}{N-1}.
\label{eq:joint-features}
\end{equation}
Here $\omega_i$ and $v_i$ are the angular and linear components of the joint screw, $p_i$ is a reference point on its axis, and $L$ is the arm reach. The binary flags indicate prismatic joints and available limits; $q_i^{\mathrm{lo}}$ and $q_i^{\mathrm{hi}}$ are the limit bounds. The last two features encode relative position along the chain. For the tool home pose $M=(R_M,p_M)$, we use $f_{\mathrm{tool}}=[p_M/L;\mathrm{rot6d}(R_M)]\in\R^9$, where $\mathrm{rot6d}$ is the continuous 6D rotation representation~\cite{zhou2019continuity}.

\textbf{Structure encoding.} Separate MLPs project joint and tool features into a common embedding space. After adding sinusoidal positional encoding, pre-norm Transformer blocks jointly encode the sequence:
\begin{equation}
[h_{\mathrm{tool}},u_1,\dots,u_N]=\mathrm{StructureEncoder}([f_{\mathrm{tool}},f_1^p,\dots,f_N^p]).
\end{equation}
By canonicalizing the kinematic description and decoupling it from joint-angle states, the encoder produces consistent structural features for arms with the same canonicalized morphology, independent of their instantaneous joint configurations. Detailed encoder specifications and hyperparameters are provided in Appendix~\ref{app:implementation}.

\textbf{State conditioning.} The shared Joint projection maps Fourier features~\cite{tancik2020fourier} $[\sin(kq_i),\cos(kq_i)]_{k=1}^{4}\in\R^8$ to a state embedding $e_i^q$. Adding it once to the corresponding joint representation yields
\begin{equation}
h_i(q)=u_i+e_i^q, \qquad i=1,\dots,N.
\end{equation}
The Tool Token receives no joint-state addition. This separation allows structure representations from the frozen StructureEncoder to be reused during policy learning while joint tokens incorporate the observed state.

\textbf{Token interface.} For an arm with $N$ joints, the representation contains one Tool Token and one token per joint: $T_{\mathrm{kin}}(q)=[h_{\mathrm{tool}},h_1(q),\dots,h_N(q)]\in\R^{(N+1)\times d_{\mathrm{model}}}$. Sequences are padded for batching, with padding masked as attention keys and excluded from losses. This shared interface accommodates different joint counts without treating padding as physical joints.

\subsubsection{Decoder: multi-task kinematic reconstruction}
\label{sec:decoder}

We train the shared kinematic representation with two complementary tasks: predicting the end-effector pose and its sensitivity to joint motion, and predicting a joint update toward a target pose. Both decoder branches use the structure and state tokens defined above; they provide pretraining supervision and are not transferred to the VLA policy.

\textbf{Forward kinematics.} Given $T_{\mathrm{kin}}(q)$, FKHead applies self-attention and predicts the end-effector pose and spatial Jacobian:
\begin{equation}
\hat{T}_{\mathrm{eef}},\hat{J}=\mathrm{FKHead}(T_{\mathrm{kin}}(q)).
\end{equation}
Let $h^{\mathrm{fk}}_{\mathrm{tool}}$ and $h^{\mathrm{fk}}_i$ denote the FK branch outputs, and let $\bar h^{\mathrm{fk}}=N^{-1}\sum_{i=1}^N h^{\mathrm{fk}}_i$ pool valid joint tokens. The pose readout uses a gated residual:
\begin{equation}
\begin{aligned}
\gamma&=\sigma\!\left(\mathrm{MLP}([h^{\mathrm{fk}}_{\mathrm{tool}};\bar h^{\mathrm{fk}}])\right),\\
h_{\mathrm{pose}}&=h^{\mathrm{fk}}_{\mathrm{tool}}+\gamma\odot W\,\mathrm{LN}(\bar h^{\mathrm{fk}}).
\end{aligned}
\label{eq:gated-readout}
\end{equation}
Here $\sigma$ is the sigmoid gate, $W$ is a learned projection, and $\mathrm{LN}$ is layer normalization. SE3Head maps $h_{\mathrm{pose}}$ to normalized position and a 6D rotation; multiplying position by $L$ and applying Gram--Schmidt to the rotation yields the metric pose $\hat T$. A joint-wise Jacobian head reads one column $\hat J_i$ from each valid joint token, multiplying its linear rows by $L$ to restore metric scale. Analytical POE poses and Jacobians supervise both outputs.

\textbf{Differential inverse kinematics.} Given a current joint state $q_t$ and target pose $T^\star$, we first compute $T_t=\FK(q_t)$ analytically. The relative pose $T_t^{-1}T^\star$, represented by translation divided by arm reach $L$ and a 6D rotation, defines the target input $r_t$. DiffIKHead attends to this target and the current kinematic tokens to predict a joint correction:
\begin{equation}
\mathrm{d}q=\mathrm{DiffIKHead}(T_{\mathrm{kin}}(q_t),r_t),
\qquad q_+=q_t+\mathrm{d}q.
\end{equation}
The update is scored by comparing analytical $\FK(q_+)$ with $T^\star$, with additional penalties on update magnitude and joint-limit violations. Gradients propagate through analytical FK to the predicted update, so inverse supervision does not depend on the accuracy of the learned FKHead or its predicted Jacobian. The two branches share the structure encoder and joint-state projection, while using separate decoder weights.

\subsubsection{Reconstruction losses}
\label{sec:stage1-losses}

\textbf{Pose reconstruction.} For poses $A=(R_A,p_A)$ and $B=(R_B,p_B)$, we define
\begin{equation}
d_L(A,B)=w_p\frac{\lVert p_A-p_B\rVert_2}{L}+w_R\,\theta(R_A^\top R_B),
\label{eq:pose-distance}
\end{equation}
where $\theta$ is the rotation geodesic angle in radians. Neither distance is squared. The FK pose loss compares the predicted pose with the analytical POE target $T^*(q)$:
\begin{equation}
\ell_{\mathrm{recon}}=d_L(\hat T(q),T^*(q)).
\label{eq:recon}
\end{equation}

\textbf{Jacobian reconstruction.} Write each spatial Jacobian column as $J_i=[J_{\omega,i};J_{v,i}]$, with angular rows followed by linear rows. We supervise joint-wise predictions using
\begin{equation}
\ell_{\mathrm{jac}}=\frac{1}{6N}\sum_{i=1}^{N}\left(
\lVert\hat J_{\omega,i}-J_{\omega,i}\rVert_2^2+
\frac{\lVert\hat J_{v,i}-J_{v,i}\rVert_2^2}{L^2}\right).
\label{eq:jac}
\end{equation}
Only linear rows are normalized by reach. Padded slots are excluded, and $N$ counts valid joints.

\textbf{Inverse-kinematics supervision.} Given a perturbed state $q_t$ and target $T^\star=T^*(q)$, the predicted update is evaluated through analytical FK at $q_+=q_t+\mathrm{d}q$:
\begin{equation}
\ell_{\mathrm{ik}}=d_L(\FK(q_+),T^\star)+\frac{\lambda_d}{N}\lVert\mathrm{d}q\rVert_2^2+\mathcal P_{\mathrm{limit}}(q_+),
\label{eq:stage1aux}
\end{equation}
\begin{equation}
\mathcal P_{\mathrm{limit}}(q_+)=\frac{1}{N}\sum_{i=1}^{N}
\left([q_i^{\mathrm{lo}}-q_{+,i}]_+ + [q_{+,i}-q_i^{\mathrm{hi}}]_+\right),
\label{eq:limit-penalty}
\end{equation}
where $[x]_+=\max(x,0)$. The damping term regularizes update magnitude, and the limit penalty is linear in the amount of violation. Targets are detached, while gradients propagate through analytical FK to the predicted update, independently of the learned FK decoder.

\textbf{Joint training objective.} Each $\mathcal L_k$ averages $\ell_k$ over configurations within each arm group and then equally over arm groups. The combined objective is
\begin{equation}
\mathcal{L}=w_{\mathrm{fk}}\mathcal{L}_{\mathrm{recon}}+w_{\mathrm{jac}}\mathcal{L}_{\mathrm{jac}}+w_{\mathrm{ik}}(t)\mathcal{L}_{\mathrm{ik}}.
\end{equation}
We use $w_{\mathrm{fk}}=1$, $w_{\mathrm{jac}}=10$, and $w_{\mathrm{ik}}(t)=0.5\min(t/5000,1)$ for training step $t\ge0$, linearly increasing the weight of the entire IK objective over the first 5,000 steps. The pose-distance weights are $w_p=4$ and $w_R=1$, and the IK damping coefficient is $\lambda_d=10^{-3}$. The joint-limit penalty has unit coefficient; all synthetic training arms provide limits, and this term is omitted when limits are unavailable. These objectives train kinematic prediction and local correction; their usefulness for policy transfer is evaluated separately in Stage 2. Encoder specifications and training hyperparameters are listed in Appendix~\ref{app:implementation}.

\subsection{Stage 2: Morphology-Conditioned VLA}\label{sec:stage2}

\begin{figure}[!htbp]
\centering
\includegraphics[width=\textwidth]{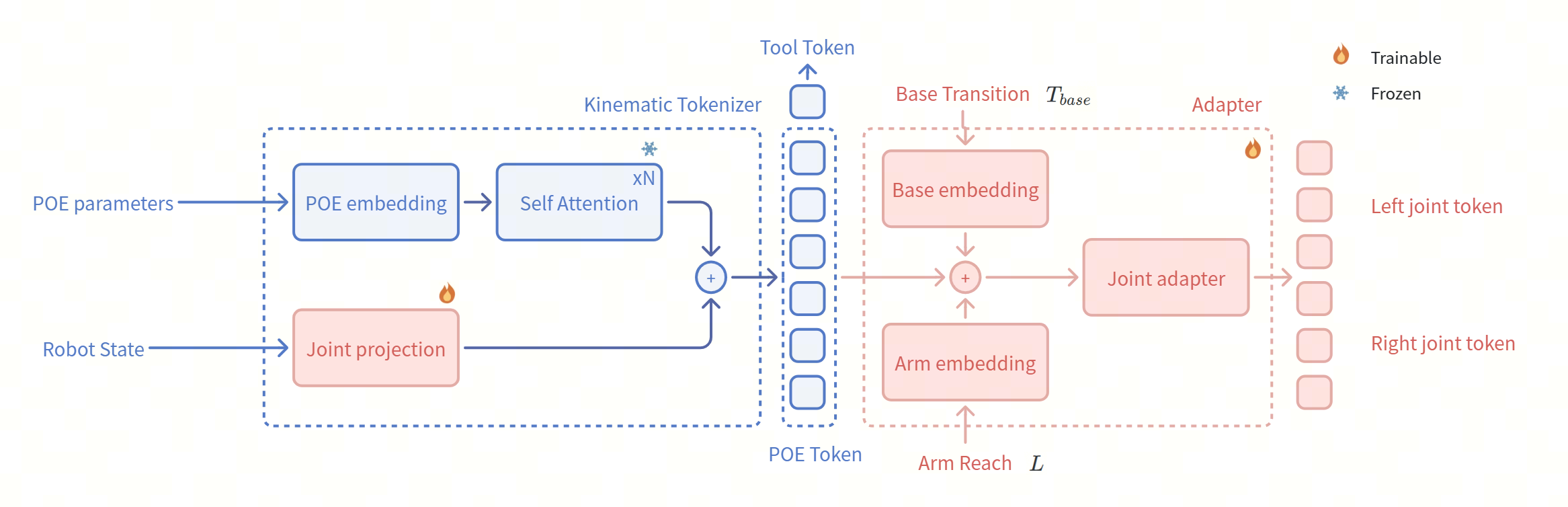}
\caption{Stage-2 conditioning, applied independently to each arm. The frozen StructureEncoder provides geometry features that are combined with joint-state embeddings; base-pose and arm-reach embeddings and the Joint adapter produce policy prefix tokens. The Tool Token contributes through structure attention but is not a separate policy prefix token.}
\label{fig:tokenizer}
\end{figure}

\subsubsection{Morphology adaptation and multimodal conditioning}
\label{sec:adapter}

The Adapter connects the pretrained kinematic representation to the VLA policy by incorporating base pose and arm reach, then projecting each joint token into the VLM embedding space (Figure~\ref{fig:tokenizer}).

\textbf{Geometric context.} For each arm, learned embeddings of its base pose $T_{\mathrm{base}}$ and reach $L$ are added to the state-conditioned joint tokens:
\begin{equation}
z_i = h_i(q_t) + \mathrm{MLP}_{\mathrm{base}}(T_{\mathrm{base}}) + \mathrm{MLP}_{\mathrm{arm}}(L).
\end{equation}
These arm-level embeddings provide mounting and scale information alongside the joint-level representation. They condition the policy through learned features rather than applying an explicit coordinate transformation to its actions.

\textbf{Policy interface.} A Joint adapter maps $g_i=\mathrm{MLP}_{\mathrm{ja}}(z_i)$ to the VLM embedding dimension of 2048. Joint state is already represented in $h_i(q_t)$; the Adapter adds no separate joint-state or world-frame EEF input. Left and right arms are processed independently using their respective geometry and state, producing joint-level tokens for the multimodal prefix, with padding masked. This preserves joint-level structure at the policy input.

\textbf{Multimodal fusion.}\label{sec:fusion} Adapter joint tokens carry arm identifiers and are placed between visual and language tokens, giving an image--kinematic-token--text prefix. Prefix attention is fully bidirectional, allowing visual, language, and kinematic features to interact. Action tokens attend bidirectionally within the action expert and can see the entire prefix, while prefix queries cannot see action keys (Figure~\ref{fig:arch}). Kinematic conditioning enters solely through prefix tokens.

\subsubsection{End-effector action generation}
\label{sec:action-space}

The policy specifies motion through end-effector targets rather than joint commands. Each arm's action contains an absolute world-frame EEF target and gripper opening:
\begin{equation}
a_{\mathrm{eef}} = [x, y, z, \phi, \theta, \psi, g] \in\R^7,
\end{equation}
where $(x,y,z)$ is position, $(\phi,\theta,\psi)$ is roll, pitch, and yaw (RPY), and $g\in[0,1]$ is normalized gripper opening. Concatenating both arms gives a 14-dimensional action. Conditioned on the multimodal prefix, the action expert generates chunks of $H_a=50$ actions using ten flow-matching steps. The simulator's low-level controller converts EEF targets into joint motion and handles redundancy resolution. KA-VLA and the baseline use the same absolute-target execution convention.

\subsubsection{Policy training}

Stage 2 learns to use the pretrained kinematic representation for task-conditioned action generation. The StructureEncoder remains frozen during policy post-training on source demonstrations. Flow matching~\cite{lipman2023flow} supervises the action sequences comprising absolute EEF targets and gripper openings:
\begin{equation}
\mathcal{L}_{\mathrm{stage2}} = \mathcal{L}_{\mathrm{flow}}.
\end{equation}
KA-VLA and the baseline initialize from $\pi_{0.5}$ weights. The four-robot setting uses the same source-only post-training set; a five-robot comparison additionally includes target demonstrations. Post-training runs for 15,000 steps with an initial learning rate of $2\times10^{-4}$, decaying to $5\times10^{-6}$, and a batch size of 384. Appendix~\ref{app:implementation} summarizes the configuration.

\ifmidtraining
\textbf{Multi-embodiment mid-training.} Between synthetic representation pretraining and downstream adaptation, we mid-train the morphology-conditioned VLA on heterogeneous real-robot demonstrations. Canonicalized structural features provide a shared description of geometry, while state and mounting information condition how common task intent is realized by each arm. Together with the EEF action interface, this supports learning reusable motion patterns across data sources rather than a separate policy for each robot. The StructureEncoder remains frozen, and the same EEF flow-matching objective is used without an auxiliary joint-action loss. The data composition and optimization settings are specified in Appendix~\ref{app:midtraining}.
\fi

\section{Experiments}
\label{sec:experiments}

\ifmidtraining
We organize evaluation around three questions: whether synthetic kinematic pretraining transfers to unseen robot morphologies, whether this representation improves cross-embodiment manipulation, and whether additional multi-embodiment policy training improves downstream capability. Representation evaluation is separate from policy evaluation; the latter distinguishes training regime from benchmark and target-data availability.

\subsection{Training Regimes and Comparisons}
\label{sec:exp-setup}

Both KA-VLA variants use the same synthetically pretrained structure encoder and EEF action interface. \textbf{Without mid-training}, the policy is initialized from the $\pi_{0.5}$ model and adapted directly to the downstream task data. \textbf{With mid-training}, the same initialization first undergoes EEF flow-matching training on heterogeneous real-robot demonstrations, followed by downstream adaptation. The structure encoder remains frozen in both regimes. The mid-training corpus combines AgiBotWorld G2A, Galaxea R1Lite, EBench Lift2, G2A/R1Lite recording subsets, DROID, and RoboMIND Franka data; dataset composition and optimization settings are in Appendix~\ref{app:midtraining}.

The $\pi_{0.5}$ baseline has no explicit kinematic prior and receives no additional mid-training. Comparing it with KA-VLA without mid-training assesses the morphology-conditioned design under matched downstream training. Comparing KA-VLA with and without mid-training measures the incremental benefit of the additional training stage. Target-inclusive X-RoboTwin training provides a separate reference, not a third mid-training regime. Raw-POE and randomly initialized encoder variants are evaluated without mid-training to examine representation learning; the latter also changes structure-encoder freezing.

\subsection{Kinematic Representation Evaluation}

The trained Stage-1 model is evaluated without weight updates on five X-RoboTwin embodiments excluded from the synthetic arm pool: Aloha-AgileX, ARX-X5, Franka, Piper, and UR5. The trajectory-based set contains 64 joint-state records per arm, totaling 640 arm states. A second set samples joint states uniformly within registered limits. We report EEF position and orientation errors, and the residual after one differential-IK update with joint perturbations $\sigma\in\{0.05,0.2,0.8\}$ rad. Appendix~\ref{app:stage1-evaluation} specifies the samples, reference poses, and aggregation.

\subsection{Downstream Policy Evaluation}

\textbf{X-RoboTwin: cross-embodiment transfer.} The dataset~\cite{xrobotwin} provides 14 manipulation tasks with 300 demonstrations per task per configuration. Four-robot adaptation uses ARX-X5, Franka, Piper, and UR5, with Aloha-AgileX reserved for evaluation. Five-robot adaptation additionally includes Aloha-AgileX demonstrations. Both KA-VLA training regimes use the four-robot adaptation protocol; the baseline and KA-VLA without mid-training also have five-robot references. Adaptation runs for 15,000 steps with batch size 384. Evaluation uses RoboTwin 2.0~\cite{robotwin2}, 10 trials per task, seed 0, and the same absolute EEF/RPY action interface. Success is pooled over 140 trials. Zero-shot denotes absence of target demonstrations during downstream adaptation, not a verified absence of target exposure in the original VLA pretraining.

\fi

\section{Results}

\subsection{Kinematic Generalization to X-RoboTwin Embodiments}
\label{sec:kinematic-generalization}

\begin{table}[!htbp]
\centering
\caption{Kinematic generalization of the trained Stage-1 model to X-RoboTwin embodiments. Mean errors relative to reference poses over 64 trajectory states per arm (128 arm states per embodiment). IK denotes the pose residual after one joint update; all perturbation samples are retained.}
\label{tab:stage1generalization}
\footnotesize
\begin{tabular}{lrrrr}
\toprule
Embodiment & FK pos (mm) & FK rot (°) & IK pos (mm) & IK rot (°) \\
\midrule
Aloha-AgileX & 7.09 & 0.59 & 26.90 & 3.37 \\
ARX-X5 & 2.63 & 0.57 & 15.58 & 3.33 \\
Franka & 2.57 & 0.39 & 25.43 & 3.40 \\
Piper & 3.31 & 0.32 & 15.26 & 3.61 \\
UR5 & 5.02 & 0.68 & 27.46 & 3.30 \\
\midrule
Overall & 4.12 & 0.51 & 22.13 & 3.40 \\
\bottomrule
\end{tabular}
\end{table}

The synthetically pretrained model reconstructs kinematics across all five X-RoboTwin embodiments without embodiment-specific weight updates (Table~\ref{tab:stage1generalization}). Across 640 arm states, mean FK error is 4.12 mm / 0.51°, with a pooled position-error 95th percentile of 7.89 mm. Mean position errors range from 2.57 mm on Franka to 7.09 mm on Aloha-AgileX, showing that accuracy varies across embodiment-specific state distributions. These results support transfer of the learned kinematic representation beyond the synthetic arm pool, while downstream policy transfer is evaluated separately below.

A single differential-IK update reduces the mean pose discrepancy from 197.46 mm / 43.55° to 22.13 mm / 3.40°. Residual position error increases with perturbation scale: 3.26, 9.82, and 50.91 mm for $\sigma=0.05$, $0.2$, and $0.8$ rad, respectively. Thus, the learned update is more accurate near the target than under large joint perturbations. An additional evaluation over 10,240 uniformly sampled arm states yields FK error of 7.37 mm / 0.99° and single-step IK residual of 26.43 mm / 4.04°, indicating reduced accuracy under uniform joint-space sampling. Appendix~\ref{app:stage1-evaluation} reports the protocol, per-embodiment results, and joint-limit sensitivity.

\ifmidtraining
\subsection{Cross-Embodiment Transfer on X-RoboTwin}
\label{sec:stage2-midtraining}

Table~\ref{tab:main} separates two experimental factors: additional multi-embodiment mid-training and target-demonstration availability during downstream adaptation. All models use the same 140-trial Aloha-AgileX evaluation after 15,000 adaptation steps.

\begin{table}[!htbp]
\centering
\caption{X-RoboTwin policy comparison. Mid-training is additional to downstream adaptation. Four-robot adaptation excludes Aloha-AgileX demonstrations; five-robot adaptation includes them.}
\label{tab:main}
\label{tab:midtraining-xrobotwin}
\footnotesize
\begin{tabular}{lrrrr}
\toprule
Method & Mid-training & Adaptation robots & Successes & Success (\%) \\
\midrule
$\pi_{0.5}$ & Without &4 & 76/140 & 54.3 \\
KA-VLA & Without &4 & 90/140 & 64.3 \\
KA-VLA & With & 4 & \textbf{96/140} & \textbf{68.6} \\
\midrule
$\pi_{0.5}$ & Without &5 & 84/140 & 60.0 \\
KA-VLA & Without &5 & 91/140 & 65.0 \\
\bottomrule
\end{tabular}
\end{table}

\textbf{Effect of morphology conditioning.} Without mid-training, KA-VLA improves four-robot transfer from 54.3\% to 64.3\%, a gain of 10.0 percentage points. It also exceeds the five-robot baseline trained with target demonstrations (60.0\%). The five-robot KA-VLA reference reaches 65.0\%, only 0.7 percentage points above four-robot KA-VLA, showing that strong transfer is possible without target-specific adaptation data in this evaluation.

\textbf{Effect of multi-embodiment mid-training.} With the architecture and four-robot adaptation protocol unchanged, mid-training increases success from 64.3\% to 68.6\%. This 4.3-point gain supports the ability of the morphology-conditioned interface to benefit from broader robot experience. Improvement is not uniform: seven tasks improve, three tie, and four decline (Table~\ref{tab:stage2-per-task}). The comparison measures the benefit of the additional training stage, rather than isolating data scale, compute, or internal motion primitives; significance is not established by these single runs.
\fi
\ifmidtraining
\subsection{Representation Ablations without Mid-Training}
\fi
\label{sec:stage2-ablations}

\begin{table}[!htbp]
\centering
\caption{Representation ablations with four source robots and no Aloha-AgileX post-training demonstrations. Each configuration is evaluated over 140 trials on Aloha-AgileX.}
\label{tab:ablation}
\footnotesize
\begin{tabular}{lrr}
\toprule
Configuration & Successes & Success (\%) \\
\midrule
$\pi_{0.5}$ baseline & 76/140 & 54.3 \\
Raw POE (no Stage-1 Tokenizer) & 74/140 & 52.9 \\
Randomly initialized encoder (no Stage-1 pretraining) & 80/140 & 57.1 \\
KA-VLA (Stage-1-pretrained Tokenizer) & \textbf{90/140} & \textbf{64.3} \\
\bottomrule
\end{tabular}
\end{table}

Table~\ref{tab:ablation} compares the baseline, raw POE conditioning, a randomly initialized encoder, and the Stage-1-pretrained kinematic representation. KA-VLA achieves 64.3\% success, compared with 52.9\% for raw POE and 57.1\% for the randomly initialized encoder. Raw POE alone does not improve over the baseline in this evaluation. These observations favor the pretrained representation, but do not isolate the effects of pretraining from structure-encoder freezing or establish a causal mechanism from single measurements.

\section{Conclusion}
\label{sec:conclusion}

KA-VLA uses synthetic kinematic supervision to learn a robot-structure representation and makes that representation available to a VLA policy through joint-level conditioning. The trained Stage-1 model generalizes to X-RoboTwin kinematics, and the KA-VLA model post-trained on four source embodiments achieves 64.3\% success on the held-out Aloha-AgileX, compared with 54.3\% for the four-embodiment baseline. It also exceeds the five-embodiment baseline trained with target demonstrations (60.0\%). Comparisons with raw geometry inputs and a randomly initialized encoder further support the value of pretrained kinematic representations in this setting.

\ifmidtraining
Multi-embodiment mid-training further improves four-source-robot transfer to 68.6\%, compared with 64.3\% without this stage. This supports the ability of the morphology-conditioned policy to benefit from heterogeneous robot experience through a shared EEF interface. The result is consistent with transferable motion knowledge, but does not identify internal motion primitives or isolate the effect of additional data from training budget. Broader embodiment coverage and physical-robot tests are still needed.
\fi

\FloatBarrier

\bibliographystyle{unsrtnat}
\begingroup
\small
\setlength{\bibsep}{2pt plus 0.3pt}
\bibliography{refs}
\endgroup

\clearpage
\appendix
\section{Experimental Setup Details}
\label{app:setup}

\subsection{Synthetic Arm-Pool Construction}
\label{sec:exp-stage1}
\label{sec:stage1-synthetic}

\begin{figure}[!t]
\centering
\includegraphics[width=\textwidth]{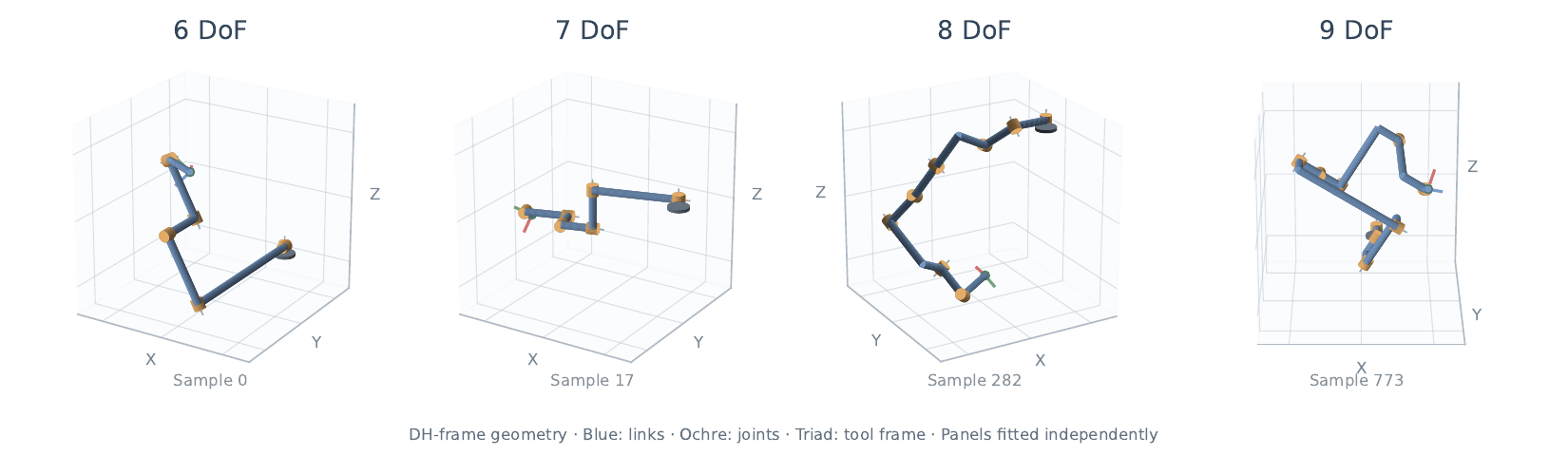}
\caption{Selected synthetic arm geometries, with one example per sampled DOF group. Blue segments depict kinematic links, ochre markers denote revolute joints, and the colored triads indicate tool frames. Each panel is fitted independently for visualization.}
\label{fig:gallery}
\end{figure}

\textbf{Geometry sampling.} We construct serial arms by sampling generalized Denavit--Hartenberg parameters, tool poses, and joint limits, then converting each chain to its POE description. Link distances combine zero, repeated, and log-uniform samples to produce intersecting axes and varied link lengths. Joint twists favor orthogonal and parallel axes, with additional perturbations and unrestricted samples; joint offsets and home angles vary the relative placement of successive axes. Lengths are normalized by the chain's span. The experimental pool contains 50,000 arms for each of 6, 7, 8, and 9 DOF, with disjoint random seeds and 1,024 held-out arms per group. Figure~\ref{fig:gallery} shows example geometries.

\textbf{Validity checks.} Generated arms undergo rejection-resampling to ensure unit-length revolute axes ($\lVert\omega_i\rVert=1$), a home-position translation norm of at least $0.05$, and non-coincident parallel axes. We also require the median Jacobian inverse condition number $\sigma_{\min}/\sigma_{\max}$ to exceed $10^{-3}$, filtering kinematically degenerate chains.

\textbf{Canonicalization.} Inspired by the kinematic canonicalization in MorphIK~\cite{clasmeier2026morphik}, we standardize base frames, joint coordinates, and geometric scale so that the encoder focuses on structural relationships rather than arbitrary parameterization or absolute arm size. These operations address three complementary sources of variation.

\emph{Base frame.} To remove dependence on the original base-frame placement, the canonical origin is set to the physical origin of the first joint, whose axis defines $+z$. The projection of the first subsequent nonparallel joint axis onto the plane perpendicular to $z$ defines $+x$. This fixes the frame orientation and the origin's position along the first joint axis; poses are expressed in this frame through a rigid transform.

\emph{Joint coordinates.} To align joint zero positions and positive directions, joint coordinates are centered at their limit midpoints and joint-axis signs are standardized in the canonical frame. With limit midpoints $m$ and axis signs $s$, this gives $q_{\mathrm{can}}=s\odot(q_{\mathrm{raw}}-m)$. The joint screws and home pose are updated consistently to preserve the physical kinematic mapping.

\emph{Geometric scale.} To remove absolute scale from the encoder's geometric inputs, joint-axis positions, the linear components of joint screws, and the tool-home translation are divided by the arm reach $L$. Relative geometry is retained, while absolute reach is supplied separately through the arm-reach embedding in Stage 2. The retained evaluation results below use the earlier legacy frame convention, not a model retrained with first-joint anchoring.

\subsection{X-RoboTwin Kinematic Generalization Protocol}
\label{app:stage1-evaluation}

\textbf{Evaluation model.} We evaluate the model after 500,000 synthetic pretraining steps without updating its weights on X-RoboTwin. The evaluation covers Aloha-AgileX, ARX-X5, Franka, Piper, and UR5, with both arms evaluated separately. Joint coordinates and robot descriptions use the legacy convention associated with these retained results.

\textbf{Trajectory samples for evaluation.} The trajectory-based evaluation uses joint states extracted from X-RoboTwin demonstrations, with 64 records per arm and 640 arm-state evaluations in total. These samples are used only to assess Stage-1 generalization, not to train the representation. The evaluator loads the fixed sample set and extracts each arm's joint coordinates using its registered state indices.

\textbf{Reference poses and metrics.} For dataset joint states $q$, reference poses are obtained as $T^\star=\FK(\mathcal S,M,q)$ using the corresponding arm's POE parameters, whose pose predictions have been checked for consistency with the dataset end-effector poses. These references are shared by FK evaluation and the single-step IK targets. We report Euclidean position error and rotation geodesic error, pooling all arm-state samples for means and percentiles.

\begin{table}[!htbp]
\centering
\caption{Single-step IK on trajectory-sampled X-RoboTwin states, grouped by joint perturbation scale. Errors before and after the learned update are measured against the same target pose, with both arms pooled.}
\label{tab:ik-perturbation}
\footnotesize
\begin{tabular}{rrrrrr}
\toprule
$\sigma$ (rad) & $n$ & Initial pos (mm) & IK pos (mm) & Initial rot (°) & IK rot (°) \\
\midrule
0.05 & 209 & 30.86 & 3.26 & 6.32 & 0.59 \\
0.20 & 206 & 119.65 & 9.82 & 24.66 & 1.45 \\
0.80 & 225 & 423.46 & 50.91 & 95.42 & 7.81 \\
\bottomrule
\end{tabular}
\end{table}

\textbf{Single-step IK.} For each target joint state $q^\star$, sample $\sigma$ uniformly from $\{0.05,0.2,0.8\}$ rad and $\epsilon\sim\mathcal{N}(0,\sigma^2 I)$, then set $q_t=q^\star-\epsilon$. Each arm uses a fixed random seed equal to its zero-based index in the evaluation order. The model predicts one update toward $\FK(q^\star)$; the residual is measured at $\FK(q_t+\mathrm{d}q)$. Neither the initial nor predicted joints are clipped, and no samples are excluded from the main results. Table~\ref{tab:ik-perturbation} separates the perturbation scales. As a sensitivity check, requiring both initial and target states to lie within registered joint limits retains 558/640 samples and gives an IK residual of 18.31 mm / 2.96°. This filter does not inspect predicted joints and does not change the FK evaluation set.

\begin{table}[!htbp]
\centering
\caption{Kinematic generalization under uniformly sampled joint states (2,048 arm states per embodiment). Same trained Stage-1 model and reference-pose convention as Table~\ref{tab:stage1generalization}; all IK perturbations are retained.}
\label{tab:stage1uniform}
\footnotesize
\begin{tabular}{lrrrr}
\toprule
Embodiment & FK pos (mm) & FK rot (°) & IK pos (mm) & IK rot (°) \\
\midrule
Aloha-AgileX & 12.78 & 1.42 & 31.59 & 4.32 \\
ARX-X5 & 7.56 & 1.46 & 23.11 & 4.59 \\
Franka & 5.42 & 0.70 & 27.60 & 3.86 \\
Piper & 4.23 & 0.57 & 18.84 & 3.68 \\
UR5 & 6.85 & 0.82 & 31.04 & 3.75 \\
\midrule
Overall & 7.37 & 0.99 & 26.43 & 4.04 \\
\bottomrule
\end{tabular}
\end{table}

\textbf{Uniform joint-state evaluation.} To examine sensitivity to the trajectory sampling distribution, we independently sample 1,024 states per arm, drawing each raw joint coordinate uniformly within its registered limits. This yields 10,240 arm states. The pretrained model, POE parameters, and single-step IK protocol are unchanged. This is a joint-space stress test, not a collection of collision-free manipulation trajectories. Table~\ref{tab:stage1uniform} shows higher FK errors than the trajectory sample for every embodiment; Aloha-AgileX has the largest mean position error at 12.78 mm. The pooled FK position-error 95th percentile is 16.78 mm. The initial mean pose discrepancy is 185.48 mm / 42.87°, reduced to 26.43 mm / 4.04° by one update. The initial-and-target-in-limits subset contains 7,913/10,240 samples and has an IK residual of 19.22 mm / 2.98°. These conditional results do not establish that predicted joint states respect limits or avoid collisions.

\subsection{Implementation Details}
\label{app:implementation}

\begin{table}[!htbp]
\centering
\caption{Implementation configuration. The VLM backbone and action expert sizes follow the $\pi_{0.5}$-paradigm reproduction baseline to ensure a fair comparison.}
\label{tab:impl}
\footnotesize
\begin{tabular}{@{}p{0.19\linewidth}p{\dimexpr0.81\linewidth-2\tabcolsep\relax}@{}}
\toprule
Item & Configuration \\
\midrule
Policy initialization & $\pi_{0.5}$ initialization; four-robot data exclude target demonstrations, five-robot data include them; target exposure in backbone pretraining is unverified \\
Kinematic Tokenizer & $L_{\mathrm{enc}}=6$, $d_{\mathrm{model}}=512$; experiment configuration: 1 Tool Token + 9 joint slots per arm, unused slots tail-masked; StructureEncoder frozen in Stage 2 \\
POE/tool features & 15-dimensional raw features + 9-dimensional $T_{\mathrm{tool}}$ features, dual MLP projection then concatenation \\
Joint features & $[\sin(kq), \cos(kq)]_{k=1}^{4}$ (8 dimensions) + MLP \\
Adapter & Base/Arm/Joint adapter all MLPs ($T_{\mathrm{base}}$, arm reach $L$ inputs), left/right arms independent \\
Action expert & flow-matching Transformer attending to the multimodal prefix, 10 inference steps, chunk $H_a=50$ \\
Stage-2 training & 15,000 steps; learning rate $2\times10^{-4}$ decaying to $5\times10^{-6}$; batch size 384; weight decay 0.01, gradient clipping 1.0, bfloat16; StructureEncoder frozen \\
Stage-2 objective & Flow matching on absolute EEF targets and gripper openings \\
Prefix interface & Image--joint--text order; bidirectional prefix attention; kinematic conditioning through prefix only \\
Stage-1 decoder heads & FK self-attention followed by gated Pose Head and separate Joint-wise Jacobian Head; IK self-attention followed by joint angle Head predicting $\mathrm{d}q$, scored through FK, without predicted-Jacobian input \\
MLP dims & SE3Head 512$\to$256$\to$9; Jacobian 512$\to$256$\to$6; IK dq 512$\to$256$\to$1 (zero-init); head\_dim 64 \\
Stage-1 arm pool & 6--9 DOF, 50,000 arms each (200,000 total), 1,024 held-out per class; versioned \\
Stage-1 model & $\sim$50M params; $d=512$, 8 heads, 6 encoder layers, 8 layers each for the FK and IK heads; dropout 0.1; max\_joints 9; shared joint projection and gated pose readout \\
Stage-1 training & 500k steps; 16-GPU DDP; 1,024 arms$\times$64 configs/GPU/step; AdamW, lr 5e-4 cosine$\to$1e-5, wd 0.01, clip 50, fp32 \\
Stage-1 loss weights & $w_{\mathrm{fk}}=1$, $w_{\mathrm{jac}}=10$, $w_{\mathrm{ik}}^{\max}=0.5$ (IK warmup 5000 steps); pose weights $w_p=4$, $w_R=1$; update damping $\lambda_d=10^{-3}$ \\
Execution control & Both policies predict absolute world-frame EEF targets $[x,y,z,\phi,\theta,\psi,g]$ with RPY (roll, pitch, yaw) orientation; redundancy resolution and joint execution by the simulator's low-level controller \\
\bottomrule
\end{tabular}
\end{table}

Table~\ref{tab:impl} gives the implementation configuration.

\section{Stage-2 Per-Task Results}
\label{app:stage2-per-task}

Table~\ref{tab:stage2-per-task} reports successes out of 10 trials per task, using seed 0 and models trained for 15,000 steps. Overall rates pool 140 trials. Four-robot settings exclude Aloha-AgileX demonstrations; five-robot settings include them.\ifmidtraining\ The KA+MT column adds mid-training before four-robot adaptation; all other columns omit mid-training.\fi

\begin{table}[!htbp]
\centering
\caption{Complete Stage-2 per-task results on Aloha-AgileX (successes/10). Base denotes the $\pi_{0.5}$ baseline, KA denotes KA-VLA with the Stage-1-pretrained Tokenizer, Raw uses raw POE without the Stage-1 Tokenizer, and Rand uses a randomly initialized encoder without Stage-1 pretraining. Four-robot columns exclude target post-training demonstrations; five-robot columns include them.}
\label{tab:stage2-per-task}
\footnotesize
\setlength{\tabcolsep}{3pt}
\ifmidtraining
\newcommand{\mtcell}[1]{& #1}
\newcommand{\tasktable}{\begin{tabular}{@{}lrrrrrrr@{}}}
\else
\newcommand{\mtcell}[1]{}
\newcommand{\tasktable}{\begin{tabular}{@{}lrrrrrr@{}}}
\fi
\tasktable
\toprule
& \multicolumn{2}{c}{4 robots} & \multicolumn{2}{c}{5 robots} & \multicolumn{2}{c}{4-robot ablations}\mtcell{4 robots} \\
\cmidrule(lr){2-3}\cmidrule(lr){4-5}\cmidrule(lr){6-7}
Task & Base & KA & Base & KA & Raw & Rand\mtcell{KA+MT} \\
\midrule
beat\_block\_hammer & 5/10 & 5/10 & 4/10 & 6/10 & 2/10 & 4/10\mtcell{7/10} \\
click\_bell & 8/10 & 10/10 & 8/10 & 8/10 & 9/10 & 9/10\mtcell{9/10} \\
grab\_roller & 7/10 & 10/10 & 7/10 & 6/10 & 6/10 & 9/10\mtcell{10/10} \\
move\_can\_pot & 0/10 & 6/10 & 0/10 & 2/10 & 3/10 & 2/10\mtcell{3/10} \\
open\_laptop & 10/10 & 10/10 & 10/10 & 10/10 & 10/10 & 10/10\mtcell{10/10} \\
place\_a2b\_left & 1/10 & 1/10 & 6/10 & 6/10 & 1/10 & 4/10\mtcell{2/10} \\
place\_bread\_basket & 2/10 & 3/10 & 3/10 & 4/10 & 4/10 & 1/10\mtcell{4/10} \\
place\_burger\_fries & 4/10 & 7/10 & 5/10 & 5/10 & 4/10 & 3/10\mtcell{7/10} \\
place\_container\_plate & 8/10 & 10/10 & 10/10 & 9/10 & 9/10 & 10/10\mtcell{9/10} \\
place\_mouse\_pad & 0/10 & 1/10 & 1/10 & 1/10 & 0/10 & 1/10\mtcell{0/10} \\
place\_phone\_stand & 2/10 & 1/10 & 2/10 & 4/10 & 0/10 & 1/10\mtcell{6/10} \\
press\_stapler & 10/10 & 8/10 & 8/10 & 10/10 & 8/10 & 10/10\mtcell{9/10} \\
shake\_bottle & 10/10 & 9/10 & 10/10 & 10/10 & 9/10 & 10/10\mtcell{10/10} \\
stack\_bowls\_two & 9/10 & 9/10 & 10/10 & 10/10 & 9/10 & 6/10\mtcell{10/10} \\
\midrule
Total successes & 76/140 & \textbf{90/140} & 84/140 & \textbf{91/140} & 74/140 & 80/140\mtcell{\textbf{96/140}} \\
Overall success (\%) & 54.3 & \textbf{64.3} & 60.0 & \textbf{65.0} & 52.9 & 57.1\mtcell{\textbf{68.6}} \\
\bottomrule
\end{tabular}
\end{table}


\ifmidtraining
\section{Multi-Embodiment Mid-Training Details}
\label{app:midtraining}

\textbf{Data composition.} Table~\ref{tab:midtraining-data} lists the nine source groups selected by the training configuration. The three RoboMIND entries are camera variants of Franka data, and multiple groups also share G2A or R1Lite hardware. Group count should therefore not be interpreted as the number of unique robot morphologies. Counts describe the merged corpus before filtering, not a verified count of examples consumed during training. Episodes with none of the requested head or wrist camera streams are excluded; unavailable individual views are masked.
\begin{table}[!htbp]
\centering
\caption{Source groups in the real-robot mid-training corpus before training-time filtering.}
\label{tab:midtraining-data}
\small
\begin{tabular}{lr}
\toprule
Source group & Episodes \\
\midrule
AgiBotWorld2026 G2A & 9,967 \\
Galaxea R1Lite & 4,403 \\
EBench Lift2 & 3,200 \\
\texttt{rw\_rl\_G2A} & 5,120 \\
\texttt{rw\_rl\_galaxea\_r1\_lite} & 7,874 \\
DROID Franka & 95,276 \\
RoboMIND Franka (1rgb) & 801 \\
RoboMIND Franka (3rgb\_2rgb) & 19,425 \\
RoboMIND Franka (3rgb\_3rgb) & 5,003 \\
\midrule
Total & 151,069 \\
\bottomrule
\end{tabular}
\end{table}

\textbf{Optimization and interface.} Mid-training uses 80,000 optimization steps and batch size 384. The launcher configuration uses AdamW with $\beta=(0.9,0.95)$, an initial learning rate of $10^{-4}$ decaying by a cosine schedule to $2.5\times10^{-6}$, weight decay 0.01, gradient clipping at 1.0, and bfloat16 computation. The StructureEncoder remains frozen. Only EEF action flow matching is used: the optional auxiliary joint-flow loss in the launcher is disabled for this experiment. Inputs retain the image--joint--text order and three camera slots; the action interface uses absolute EEF targets with RPY orientation, action chunks of 50, and action masking for heterogeneous embodiments. This stage precedes the 15,000-step downstream X-RoboTwin adaptation.
\fi

\end{document}